\documentclass[11pt,letterpaper]{article}
\usepackage[T1]{fontenc}
\usepackage{lmodern}
\usepackage[margin=1in]{geometry}
\usepackage{microtype}
\usepackage{amsmath,amssymb,booktabs,graphicx,cite}
\usepackage[font=small,labelfont=bf]{caption}
\usepackage{placeins}
\usepackage[hidelinks]{hyperref}
\newcommand{\ours}{PoSE}
\newcommand{\mn}[1]{$-$#1}
\newcommand{\diag}{\operatorname{diag}}
\newcommand{\N}{\mathcal{N}}
\hypersetup{pdftitle={PoSE: Complementary Predictive and Structural Energies for Time Series Anomaly Detection},pdfauthor={Manikandan Ravikiran and Aditi Gautam}}
\title{PoSE: Complementary Predictive and Structural Energies for Time Series Anomaly Detection}
\author{Manikandan Ravikiran \qquad Aditi Gautam\\[0.45em] NVIDIA}
\date{}
\begin{document}
\maketitle
\begin{center}
\small \href{mailto:mravikiran@nvidia.com}{\texttt{mravikiran@nvidia.com}}\qquad
\href{mailto:adgautam@nvidia.com}{\texttt{adgautam@nvidia.com}}
\end{center}
\begin{abstract}
When a persistent anomaly enters a forecaster's input context,
the forecast can begin to follow it, reducing the prediction error
used to detect it. We introduce Point and Shape Evidence (PoSE),
a source-fitted detector that combines predictive energy with
deviations in multiscale window statistics. We characterize how
much predictive energy can remain under bounded forecast
adaptation and identify a component that forecast changes cannot
cancel. Across three frozen forecasting foundation models, PoSE
improves the precision--recall volume under the surface from
0.29--0.30 to 0.38--0.39 on TSB-AD-U and average precision from
0.18--0.20 to approximately 0.34 on EasyTSAD, relative to plain
forecast error. On EasyTSAD, PoSE with Chronos-2 also improves
average precision by 0.062 over a forecaster-free structural
baseline. Multivariate results are mixed, and PoSE requires
a clean target history for normalization.
\end{abstract}

\section{Introduction}
Time series foundation models (TSFMs), including Chronos-2~\cite{chronos2}, TimesFM~\cite{timesfm} and Toto~\cite{toto}, enable transferable forecasting. However, direct anomaly detection using prediction errors remains limited~\cite{tsbad,oneliners}. Predictive consistency differs from statistical normality: observations consistent with contextual forecasts may remain anomalous relative to a normal reference distribution.

\begin{figure}[!htbp]
\centering
\includegraphics[width=\linewidth]{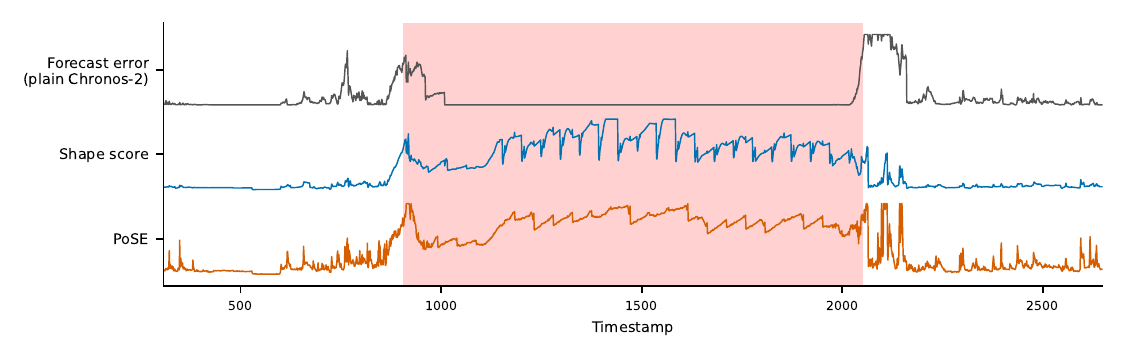}
\caption{Persistent structural evidence despite diminishing forecast errors
(TSB-AD, OPPORTUNITY, Chronos-2). Red marks the labeled anomaly.
Display scaling uses the 0.5th and 99.5th percentiles of each trace.
VUS-PR is 0.09 for plain forecast error, 0.99 for shape-only scoring,
and 0.82 for PoSE.}
\label{fig:teaser}
\end{figure}

Two limitations motivate our approach. First, isotropic residual scores disregard directional variability and temporal error correlations. Second, pointwise predictive agreement does not imply agreement across temporal scales. A forecaster may adapt to a persistent abnormal regime,
suppressing prediction errors while structural discrepancies
remain detectable (Fig.~\ref{fig:teaser}).

Gaussian forecast-error modelling~\cite{malhotra2015,hundman2018}, subspace process monitoring~\cite{jackson1979,tipping1999,qin} and temporal descriptors~\cite{page1954,catch22} provide complementary statistical tools. Recent TSFM adapters~\cite{ncl,star,chronosad} modify representations or train additional modules. Classical subspace monitoring measures departures from a fixed normal reference; it does not explicitly separate the changes a contextual forecaster can absorb from those outside its correction subspace. We retain the frozen forecaster and fit an external score on normal source histories.

We introduce \ours{} (Point and Shape Evidence): (i) source-regularized predictive energy retaining complementary source evidence; (ii) exact masking and aggregation-gap characterizations under stated assumptions; and (iii) controlled evaluation of predictive and multiscale structural evidence across three TSFMs and four benchmark collections. Detector parameters remain fixed at inference; a clean target reference supplies normalization.

\section{Proposed Method}
\label{sec:method}
\subsection{Source-Regularized Predictive Energy}
Let $X\in\mathbb R^{T\times C}$ be a series with $C$ channels. For channel $c$ and origin $o$, a frozen forecaster returns $(b,z)=\mathcal F(X_{o-L+1:o,c})$, with forecast $b\in\mathbb R^H$ and feature $z\in\mathbb R^p$. Let $x\in\mathbb R^H$ be the observed continuation. Unless otherwise stated, we use $L=H=96$, origin stride
$\Delta=48$, and channel-wise standardization from a clean
target reference (the training prefix on TSB-AD, also scored).

Let $m_0,\hat\Sigma$ be the mean and covariance of standardized source continuations. Retain 32 leading and 16 trailing eigenvectors $U=[u_j]_{j=1}^{J}$ ($J=48$), with corresponding eigenvalues $\ell_j$. Define $P_\perp=I-UU^\top$ and
\begin{equation}
\begin{aligned}
\nu&=(\operatorname{tr}\hat\Sigma-\textstyle\sum_j\ell_j)/(H-J),\\
\lambda_j&=(\ell_j+\nu)/2,\quad
\tau_j^0=\mathbb E_{\rm src}[(u_j^\top(x-b))^2].
\end{aligned}\label{eq:geometry}
\end{equation}
This PPCA-inspired covariance model shrinks retained eigenvalues towards the discarded spectral mean. Let $\Lambda=\diag(\lambda)$, $\mathcal T=\diag(\tau)$ with $\tau_j=\tau_j^0 e^{\xi_j}$ and $|\xi_j|\leq\log4$. Assume independent $f\sim\N(0,\Lambda)$, $\varepsilon\sim\N(0,\nu P_\perp)$, $e\sim\N(0,\mathcal T)$, with $x=m_0+Uf+\varepsilon$ and $a_0=U^\top(b-m_0)=f+e$. The uncentered second moment $\tau_j^0$ includes squared bias; this is a scoring surrogate, not calibrated forecast uncertainty.

Normal prediction reconciles source and forecast information by minimizing
\begin{equation}
 f^*=\arg\min_f\tfrac12 f^\top\Lambda^{-1}f+\tfrac12(f-a)^\top\mathcal T^{-1}(f-a),
\label{eq:variational_prediction}
\end{equation}
where $a=a_0$ in the Gaussian model. A feature-dependent correction uses $a=a_0+0.1\kappa(z)\odot(\omega(z)-a_0)$, with $\kappa_j\in(0,2)$ and $\omega_j\in(-2\sqrt{\lambda_j},2\sqrt{\lambda_j})$. The correction is a convex interpolation with reference weight $0.1\kappa_j<0.2$, not an absolute perturbation bound. Stationarity gives the unique solution $f^*=\rho\odot a$; Gaussian conditioning for the uncorrected model gives $V=\diag(v)$. Thus the scoring mean and covariance are
\begin{equation}
\begin{aligned}
\rho_j&=\lambda_j/(\lambda_j+\tau_j),&v_j&=\rho_j\tau_j,\\
\mu&=m_0+U(\rho\odot a),&\Sigma_P&=UVU^\top+\nu P_\perp.
\end{aligned}\label{eq:pointcov}
\end{equation}
For $r=x-\mu$, the quadratic predictive energy decomposes as
\begin{equation}
\mathcal E_P=r^\top\Sigma_P^{-1}r=
\underbrace{\sum_j\frac{(u_j^\top r)^2}{v_j}}_{T^2}+
\underbrace{\frac{\|P_\perp r\|^2}{\nu}}_{Q}.
\label{eq:decomp}
\end{equation}
Since $v_j^{-1}=\lambda_j^{-1}+\tau_j^{-1}$, the precision separates into
\begin{equation}
\Sigma_P^{-1}=U(\Lambda^{-1}+\mathcal T^{-1})U^\top+\nu^{-1}P_\perp.
\label{eq:precision}
\end{equation}
Thus $T^2$ combines source and forecast precision; $Q=\|P_\perp(x-m_0)\|^2/\nu$ is independent of the forecast for fixed $x$. 

For causal scoring, precompute $A=\operatorname{chol}(\Sigma_P)$ (lower triangular) and set $\zeta=A^{-1}r$. At offset $k$,
\begin{equation}
 \begin{aligned}
 P_{o,k}&=\tfrac12(\zeta_k^2+2\log A_{kk}+\log 2\pi)\\
 &=-\log p_P(r_k\mid r_{1:k-1}).
\end{aligned}\label{eq:point}
\end{equation}
With fixed normalization and forecast information, only observations through $o+k$ are needed; scoring the reference prefix is not strictly online. Summing over $k$ recovers the Gaussian negative log-likelihood $\mathcal L_P=\tfrac12(\mathcal E_P+\log|\Sigma_P|+H\log2\pi)$.
\subsection{Multiscale Structural Innovations}
Let $\tilde x,\hat x$ share the observed history up to $o$ and follow $x,\mu$ thereafter. At $t=o+k$, define $\Phi_t(x)=\bigoplus_{w\in\{8,32,96,256\}}\psi(W_t^w(x))$, where $W_t^w$ ends at $t$ and $\psi$ returns mean, standard deviation, range, minimum, maximum and mean absolute increment. Range is redundant with minimum and maximum; removing it changes scores by at most 0.001. The Gaussian is therefore a regularized surrogate on redundant descriptors, not an exact density of their constrained support. The descriptor difference $d_t=\Phi_t(\tilde x)-\Phi_t(\hat x)$ is partitioned into short ($d_S$: widths 8,32) and long ($d_B$: 96,256) blocks of 12 dimensions each. Set $y=[r_k,d_S^\top,d_B^\top]^\top\in\mathbb R^{25}$ and standardize $\tilde y=D^{-1}(y-m_D)$ using source statistics. We fit
\begin{equation}
\begin{aligned}
q(\tilde y\mid g)&=\N(\mu_D(g),\Sigma_D(g)),\\
\Sigma_D(g)&=U_D\diag(\lambda_D\odot e^{a_D})U_D^\top\\
&\quad+\diag(\nu_D\odot e^{\vartheta(g)}),
\end{aligned}\label{eq:shape}
\end{equation}
where $U_D,\lambda_D$ are 12 retained source descriptor directions and their associated spectral variances, $\nu_D$ contains residual coordinate variances and $a_D$ is learned. The feature $g$ contains the channel feature, mean channel feature and horizon position. A 128-unit SiLU hidden layer produces bounded mean shifts in $\operatorname{span}(U_D)$ and bounded log-variance offsets $\vartheta(g)$.

For a Gaussian block partition $(u,v)$ in standardized coordinates, the conditional innovation and covariance are
\begin{equation}
\begin{aligned}
 e_{v|u}&=v-m_v-\Sigma_{vu}\Sigma_{uu}^{-1}(u-m_u),\\
 \Sigma_{v|u}&=\Sigma_{vv}-\Sigma_{vu}\Sigma_{uu}^{-1}\Sigma_{uv}.
\end{aligned}\label{eq:schur}
\end{equation}
For fixed $g$, $\operatorname{Cov}_q(e_{v|u},u\mid g)=0$ under the fitted model. The shape scores are
\begin{equation}
 \begin{aligned}
 S_{o,k}&=-\log q(d_S\mid r_k,g),\\
 B_{o,k}&=-\log q(d_B\mid r_k,d_S,g).
\end{aligned}\label{eq:shapescores}
\end{equation}
Each conditional NLL is $\tfrac12(e_{v|u}^\top\Sigma_{v|u}^{-1}e_{v|u}+\log|\Sigma_{v|u}|+d_v\log2\pi)$ plus the log-Jacobian $\log|D_v|$ of the corresponding block. 
\subsection{Composite Evidence and Variational Aggregation}
Writing $h=r_{1:k-1}$ and suppressing fixed forecast information, $\tilde p=p_P(r_k\mid h)q(d_S\mid r_k,g)q(d_B\mid r_k,d_S,g)$ preserves the point marginal by integration, with NLL $P+S+B$~\cite{melding}. This is a surrogate model that omits additional dependence on $h$; overlapping windows motivate composite rather than trajectory likelihood~\cite{composite}. We use the weighted score
\begin{equation}
 E_{o,k,c}=\frac{P_{o,k,c}+\alpha S_{o,k,c}+\beta B_{o,k,c}}{1+12\alpha+12\beta},\label{eq:combine}
\end{equation}
where $\alpha=0.5,\beta=0.1$. This is a weighted composite score, not a normalized likelihood. Pool channels by the mean $\bar E_{o,k}$ of the largest $\lceil C/4\rceil$ scores. For origins $\mathcal O_t$ covering $t$, aggregate using
\begin{equation}
\begin{aligned}
s_t&=\min_{q\in\Delta_M}\left\{\sum_{o\in\mathcal O_t}q_o\bar E_{o,t-o}+\eta^{-1}D_{\rm KL}(q\|u)\right\}\\
&=-\eta^{-1}\log\left[M^{-1}\sum_{o\in\mathcal O_t}e^{-\eta\bar E_{o,t-o}}\right],
\end{aligned}\label{eq:pool}
\end{equation}
where $M=|\mathcal O_t|$, $u$ is uniform, and $\eta=C(1+12\alpha+12\beta)$. The equality follows by minimizing on the simplex, yielding $q_o^*\propto e^{-\eta\bar E_{o,t-o}}$. Thus $\min_o\bar E_{o,t-o}\leq s_t\leq M^{-1}\sum_o\bar E_{o,t-o}$: aggregation favours lower-energy explanations after combining point and shape evidence; a low-scoring origin can suppress anomaly evidence.

\emph{Fitting:} Optimize the point Gaussian NLL with regularization for 60 Adam steps on cached source forecasts; freeze it and fit the descriptor NLL with AdamW and early stopping on the final 20\% of source histories. Both use small penalties, including an NCL-inspired term~\cite{ncl}. Source histories are scaled using their first 80\%; features are standardized and clipped to $[-8,8]$. Point and shape variance floors are $10^{-3}$ and $10^{-2}$, respectively. Both use learning rate $10^{-3}$. Additional fitting settings are in the supplement.
\section{Mathematical Characterization}
\label{sec:analysis}
\emph{Proposition 1 (Adaptation-induced masking):} Fix the fitted covariance, source basis and normalization. Under the nominal scoring model $r\sim\N(0,\Sigma_P)$, let a deterministic signal perturbation $d$ and corrected projected forecast perturbation $\Delta a$ induce $x'=x+d$ and $a'=a+\Delta a$. The expected excess horizon energy is
\begin{equation}
\begin{aligned}
\mathcal M(d,\Delta a)&=\mathbb E[\mathcal E_P(r')-\mathcal E_P(r)]\\
&=\sum_j\frac{(u_j^\top d-\rho_j\Delta a_j)^2}{v_j}
+\frac{\|P_\perp d\|^2}{\nu}.
\end{aligned}\label{eq:masking}
\end{equation}
For bounds $|\Delta a_j|\leq b_j$ with $b_j\geq0$, the exact minimum is
\begin{equation}
\min_{|\Delta a_j|\leq b_j}\mathcal M=
\frac{\|P_\perp d\|^2}{\nu}+\sum_j\frac{(|u_j^\top d|-\rho_j b_j)_+^2}{v_j},
\label{eq:maskfloor}
\end{equation}
where $(z)_+=\max(z,0)$. Unrestricted adaptation leaves only the complementary term.
\emph{Proof:} Expand the quadratic at $r'=r+d-U(\rho\odot\Delta a)$; the cross term vanishes in expectation since $\mathbb E[r]=0$. Orthogonal decomposition gives (\ref{eq:masking}). Each retained term is minimized by clipping $u_j^\top d/\rho_j$ to $[-b_j,b_j]$, proving (\ref{eq:maskfloor}). \hfill$\square$

The result interpolates between fixed and unrestricted forecast changes. Bounds are hypothetical, not measured properties of the forecaster. The floor concerns expected horizon energy, not timestamp scores or detection probability; data-dependent adaptation may violate the zero-cross-term assumption.

\emph{Proposition 2 (Origin disagreement):} Let $F_\eta(e)=-\eta^{-1}\log(M^{-1}\sum_i e^{-\eta e_i})$. For common origins and $\eta>0$, let $w_j\geq0$, $\sum_jw_j=1$, $\bar e=\sum_jw_je_j$. Define $q_j^*=\operatorname{softmax}(-\eta e_j)$ and $q^*=\operatorname{softmax}(-\eta\bar e)$. Then
\begin{equation}
\begin{aligned}
F_\eta(\bar e)-\sum_jw_jF_\eta(e_j)
&=\eta^{-1}\sum_jw_j D_{\rm KL}(q^*\|q_j^*)\\
&\geq0.
\end{aligned}\label{eq:jointpool}
\end{equation}
\emph{Proof:} For any $q$ on the simplex, $q^\top e_j+\eta^{-1}D_{\rm KL}(q\|u)=F_\eta(e_j)+\eta^{-1}D_{\rm KL}(q\|q_j^*)$. Weight and sum at $q=q^*$ to obtain (\ref{eq:jointpool}). \hfill$\square$

The gap vanishes exactly when all positively weighted components agree on origin distributions. For one channel, use origin vectors $P,S/12,B/12$ and weights proportional to $(1,12\alpha,12\beta)$. This identity does not imply better rankings and need not extend through nonlinear channel pooling or differing temperatures.
\section{Experiments}
\label{sec:exp}
\emph{Setup:} TSB-AD~\cite{tsbad} comprises 350 univariate (U) and 180 multivariate (M) files, with an extended 822-file U inventory; EasyTSAD~\cite{easy} has 415 target curves (383 anomalous); TAB~\cite{tab} has 1,635 U and 220 M series; mTSBench~\cite{mtsbench} has 344 M series. We use native VUS-PR~\cite{vus}, except average precision (AP) on EasyTSAD. For EasyTSAD, each dataset uses its own source curves (419 total); elsewhere, a model fitted on 243 EasyTSAD histories is transferred unchanged. Plain squared forecast error uses identical windows and scaling but mean pooling, which performs better for that baseline (0.297 vs. 0.270 on TSB-U, Chronos-2). Results average three seeds (SD $\leq0.006$). Seeds are averaged first. TSB-AD bootstraps families then files for component comparisons and files for ablations; EasyTSAD resamples curves within datasets. TSB weights files equally; EasyTSAD AP weights datasets equally. The 350 files are a subset of the 822. Benchmarks informed development and default weights.
\begin{table}[!htbp]
\centering
\caption{Plain forecast error $\to$ \ours{} across three backbones.
Scores are VUS-PR except on EasyTSAD, which uses average precision (AP).
Bold marks the higher score in each cell. \ours{} scores are averaged
over three seeds.}
\label{tab:main}
\small
\setlength{\tabcolsep}{4.5pt}
\renewcommand{\arraystretch}{1.12}
\begin{tabular}{lccc}
\toprule
Benchmark & Chronos-2 & TimesFM-2.5 & Toto-2 \\
\midrule
TSB-AD-U & 0.297$\to$\textbf{0.382} & 0.291$\to$\textbf{0.387} & 0.298$\to$\textbf{0.387} \\
TSB-AD-M & 0.293$\to$\textbf{0.317} & 0.292$\to$\textbf{0.317} & 0.296$\to$\textbf{0.317} \\
EasyTSAD (AP) & 0.193$\to$\textbf{0.338} & 0.183$\to$\textbf{0.336} & 0.197$\to$\textbf{0.340} \\
TAB-U & 0.245$\to$\textbf{0.256} & 0.249$\to$\textbf{0.264} & 0.254$\to$\textbf{0.261} \\
TAB-M & \textbf{0.412}$\to$0.331 & \textbf{0.410}$\to$0.331 & \textbf{0.401}$\to$0.335 \\
mTSBench & \textbf{0.256}$\to$0.255 & 0.254$\to$\textbf{0.260} & 0.251$\to$\textbf{0.258} \\
\bottomrule
\end{tabular}

\end{table}
\begin{table}[!htbp]
\centering
\caption{Component scores and controls for Chronos-2. Gauss.\ fits a
full-covariance Gaussian to source forecast errors~\cite{malhotra2015}.
Shape$^\varnothing$ scores observed window statistics without a
forecaster. Shape scores differences between observed and
forecast-reference window descriptors. Scores are VUS-PR except on
EasyTSAD (AP). Bold marks the highest score in each row.}
\label{tab:parts}
\small
\setlength{\tabcolsep}{4.5pt}
\renewcommand{\arraystretch}{1.12}
\begin{tabular}{lcccccc}
\toprule
 & \multicolumn{3}{c}{Forecast errors} & \multicolumn{2}{c}{Window stats.} & \\
\cmidrule(lr){2-4}\cmidrule(lr){5-6}
Benchmark & Plain & Gauss. & Point & Shape$^\varnothing$ & Shape & \ours{} \\
\midrule
TSB-AD-U & 0.297 & 0.287 & 0.288 & 0.355 & 0.368 & \textbf{0.382} \\
TSB-AD-U (822) & 0.327 & 0.395 & 0.405 & 0.344 & 0.348 & \textbf{0.433} \\
TSB-AD-M & 0.293 & 0.268 & 0.276 & 0.314 & 0.310 & \textbf{0.317} \\
EasyTSAD (AP) & 0.193 & 0.270 & 0.259 & 0.276 & 0.296 & \textbf{0.338} \\
\bottomrule
\end{tabular}
\end{table}

\emph{Results:} Table~\ref{tab:main} shows consistent univariate gains across forecasters, including 29--33\% relative on TSB-U. PoSE improves 224--231 of 350 TSB-U files and 295--298 of 383 anomalous EasyTSAD curves (sign test $p<0.001$). TSB-M gains are not significant by the sign test ($p\geq0.2$); TAB-M regresses; mTSBench improves modestly for TimesFM and Toto.


\emph{Complementarity:} Although shape-only scoring is strongest in the illustrative
series of Fig.~\ref{fig:teaser}, Table~\ref{tab:parts} shows
that the combined score exceeds either component in
aggregate on each listed benchmark.  Dataset-group analysis further shows that point evidence
outperforms shape evidence in 13 of 46 groups, while the
combination remains within 0.05 of the better component
in 41 groups (see supplementary Fig.~2). The full-covariance raw-error Gaussian is within 0.011 of the proposed point score: structured fusion provides interpretation, not consistent accuracy gains. Forecaster-free shape scoring already exceeds plain errors on all four rows; the incremental PoSE gains are 0.027, 0.090 and 0.062 on TSB-U, 822 and EasyTSAD, respectively (paired 95\% CIs exclude zero, but TSB-U not after Holm correction). On TSB-M the difference is negligible (0.003; CI for forecaster-free shape minus PoSE $[-0.025,0.020]$).

\begin{table}[!htbp]
\centering
\caption{Chronos-2 ablations. The first row reports absolute PoSE
scores. Subsequent rows report the ablation score minus the full PoSE
score. Scores are VUS-PR except on EasyTSAD (AP). Bold indicates that
the paired 95\% bootstrap confidence interval excludes zero and the
Holm-adjusted Wilcoxon $p<0.05$ across 100 tests. TAB-U was excluded
from significance testing. The 822-series inventory includes the
standard 350-series TSB-AD-U set.}
\label{tab:ablation}
\small
\setlength{\tabcolsep}{4.5pt}
\renewcommand{\arraystretch}{1.12}
\begin{tabular}{lrrrrr}
\toprule
Change & TSB-U & 822 & TSB-M & Easy & TAB-U \\
\midrule
\ours{} (absolute) & 0.382 & 0.433 & 0.317 & 0.338 & 0.256 \\
\midrule
No $Q$ term & \textbf{\mn{.163}} & \textbf{\mn{.169}} & \textbf{\mn{.048}} & \textbf{\mn{.128}} & \mn{.126} \\
Diagonal $\Sigma_P$ & .000 & \textbf{\mn{.059}} & +.004 & \textbf{\mn{.012}} & \mn{.044} \\
No correction & \mn{.013} & \textbf{+.022} & \textbf{\mn{.025}} & +.004 & +.026 \\
\midrule
Short windows only & \mn{.010} & \textbf{\mn{.018}} & +.001 & +.009 & \mn{.019} \\
Long windows only & \textbf{\mn{.029}} & \textbf{\mn{.065}} & \mn{.014} & \textbf{\mn{.099}} & \mn{.035} \\
Observed stats only & +.013 & \textbf{+.022} & +.002 & +.009 & +.019 \\
\midrule
Pool first & \textbf{\mn{.036}} & +.005 & \textbf{\mn{.012}} & \textbf{\mn{.039}} & +.015 \\
Unconditional sum & +.003 & +.001 & \textbf{+.002} & +.001 & +.003 \\
No NCL penalty & \mn{.001} & \textbf{\mn{.003}} & .000 & .000 & \mn{.003} \\
\bottomrule
\end{tabular}
\end{table}
\emph{Ablations:} Removing $Q$ costs 0.048--0.169 (Table~\ref{tab:ablation}), supporting complementary geometry but not isolating invariance as the causal mechanism. Diagonal covariance hurts the 822 inventory and EasyTSAD. Leading-only bases change scores by at most 0.004. Unconditional fusion wins in 43 of 48 weight settings, so conditioning offers interpretation rather than accuracy gains. Pooling first costs 0.036 on TSB-U and 0.039 AP on EasyTSAD but helps the 822 inventory and TAB-U. Mean origin pooling improves TSB-U by 0.016 but costs 0.006 AP on EasyTSAD.

\emph{Source transfer:} Using 25\% of source histories retains TSB-U VUS-PR of 0.379 versus 0.382; excluding target families changes TSB-U/M by at most 0.002. In a separate contamination cohort, 10\% anomalous source windows changes TSB-U/M from 0.385/0.314 to 0.387/0.316 and EasyTSAD AP from 0.401 to 0.391 (five datasets). See the supplement for further settings.
\begin{table}[!htbp]
\centering
\caption{Plain forecast error $\to$ \ours{} VUS-PR for selected mTSBench
groups. $N$ is the number of series in each group. Wins count the groups
in which \ours{} improves VUS-PR across all 19 groups, using unrounded
means. Full group results appear in the supplement.}
\label{tab:hetero}
\small
\setlength{\tabcolsep}{4.5pt}
\renewcommand{\arraystretch}{1.12}
\begin{tabular}{lrccc}
\toprule
Dataset & $N$ & Chronos-2 & TimesFM & Toto-2 \\
\midrule
GECCO & 1 & 0.619$\to$0.433 & 0.641$\to$0.517 & 0.582$\to$0.481 \\
MITDB & 47 & 0.204$\to$0.174 & 0.212$\to$0.175 & 0.211$\to$0.174 \\
OPPORTUNITY & 13 & 0.017$\to$0.024 & 0.016$\to$0.023 & 0.017$\to$0.023 \\
SMAP & 48 & 0.210$\to$0.230 & 0.212$\to$0.237 & 0.213$\to$0.237 \\
SMD & 18 & 0.463$\to$0.583 & 0.450$\to$0.592 & 0.451$\to$0.587 \\
SVDB & 78 & 0.231$\to$0.223 & 0.232$\to$0.226 & 0.232$\to$0.225 \\
CICIDS & 5 & 0.302$\to$0.384 & 0.300$\to$0.382 & 0.299$\to$0.381 \\
\midrule
Wins (/19) & -- & 9 & 12 & 12 \\
\bottomrule
\end{tabular}
\end{table}

\emph{Multivariate heterogeneity:} On mTSBench, 9/12/12 of 19 dataset groups improve for Chronos-2/TimesFM/Toto; nine improve for all three, four are mixed and six decline for all three (Table~\ref{tab:hetero}). SMD gains 26--31\% and SMAP 10--12\%. MITDB, SVDB and MSL decline across all three and comprise 151/344 series. Equal-group mean VUS-PR changes are +0.0008/+0.0103/+0.0111, versus file-weighted changes of $-0.0010$/+0.0057/+0.0072. These are descriptive, not significance claims. On TAB-M, Chronos-2 improves ASD from 0.141 to 0.174 and SWaT from 0.122 to 0.615 (one series).

\emph{Comparison and limitations:}
Table~\ref{tab:position} compares detectors with differing target
access and reports two \ours{} inference settings. The default
uses $L=96$, $\Delta=48$, and softmin overlap aggregation.
The additional setting uses $L=384$, $\Delta=12$, and mean overlap
aggregation without retraining. Both use $H=96$. Across the three
backbones, the additional setting achieves 0.4155--0.4165 VUS-PR
on TSB-AD-U and 0.3500--0.3580 AP on EasyTSAD. The two settings
use different checkpoint lineages and evaluate 344 and 348
mTSBench series, respectively. For Chronos-2 under the default
setting, replacing fixed target normalization with rolling
past-only normalization reduces TSB-AD-U VUS-PR from 0.382 to
0.153--0.178.

\begin{table}[!htbp]
\centering
\caption{Selected detector comparisons with differing target access.
Easy denotes EasyTSAD (AP). Other columns report VUS-PR.
TimesFM denotes TimesFM-2.5. The additional inference rows average
three saved seeds without retraining. $L$ applies to both forecast
and feature contexts, and $H=96$ in both settings.
The default and additional settings use 344 and 348 mTSBench series,
respectively. Bold marks column maxima above the additional
inference block.}
\label{tab:position}
\small
\setlength{\tabcolsep}{4.5pt}
\renewcommand{\arraystretch}{1.06}
\begin{tabular}{lrrrrrr}
\toprule
Method & TSB-U & TSB-M & Easy & TAB-U & TAB-M & mTS \\
\midrule
\multicolumn{7}{l}{\textit{Fixed rule}} \\
Last-3 error & 0.278 & 0.256 & 0.285 & 0.240 & 0.314 & 0.199 \\
Variance-100 & 0.336 & 0.361 & 0.164 & 0.141 & 0.350 & 0.331 \\
\midrule
\multicolumn{7}{l}{\textit{Fit on unlabelled test}} \\
Sub-PCA & 0.417 & -- & 0.217 & -- & -- & -- \\
PCA & -- & 0.413 & -- & -- & -- & 0.348 \\
Isolation F. & 0.343 & 0.361 & 0.133 & 0.180 & 0.339 & 0.311 \\
Matrix Profile & 0.345 & -- & 0.188 & 0.183 & -- & -- \\
\midrule
\multicolumn{7}{l}{\textit{Fit on normal target prefix}} \\
CNN & 0.384 & 0.354 & 0.254 & 0.240 & 0.421 & 0.299 \\
OmniAnomaly~\cite{omni} & 0.326 & 0.315 & 0.170 & 0.218 & 0.354 & 0.249 \\
StreamVAE & 0.438 & \textbf{0.424} & -- & 0.161 & 0.430 & -- \\
TimesNet~\cite{timesnet} & 0.372 & 0.389 & 0.256 & 0.148 & 0.410 & 0.355 \\
TranAD~\cite{tranad} & 0.282 & 0.318 & 0.162 & 0.205 & 0.348 & 0.254 \\
USAD~\cite{usad} & 0.396 & 0.403 & -- & 0.181 & 0.347 & 0.339 \\
PaAno (PAI) & \textbf{0.585} & 0.405 & 0.289 & 0.329 & \textbf{0.491} & \textbf{0.362} \\
\midrule
\multicolumn{7}{l}{\textit{Pretrained, no target fit}} \\
MOMENT~\cite{moment} & 0.366 & -- & 0.212 & 0.152 & -- & -- \\
Time-RCD~\cite{timercd} & 0.491 & -- & \textbf{0.377} & \textbf{0.410} & -- & -- \\
TSPulse~\cite{tspulse} & 0.411 & -- & -- & 0.157 & -- & -- \\
\midrule
\multicolumn{7}{l}{\textit{Source-fitted, fixed target scaling}} \\
Chronos-2 + PoSE & 0.382 & 0.317 & 0.338 & 0.256 & 0.331 & 0.255 \\
TimesFM + PoSE & 0.387 & 0.317 & 0.336 & 0.264 & 0.331 & 0.260 \\
Toto-2 + PoSE & 0.387 & 0.317 & 0.340 & 0.261 & 0.335 & 0.258 \\
\midrule
\multicolumn{7}{l}{\textit{Additional inference: $L=384$,
$\Delta=12$, mean overlap}} \\
Chronos-2 + PoSE
& 0.4158 & 0.3363 & 0.3580 & 0.2771 & 0.3611 & 0.2816 \\
TimesFM-2.5 + PoSE
& 0.4155 & 0.3360 & 0.3500 & 0.2803 & 0.3612 & 0.2814 \\
Toto-2 + PoSE
& 0.4165 & 0.3378 & 0.3570 & 0.2762 & 0.3617 & 0.2838 \\
\bottomrule
\end{tabular}
\end{table}

\FloatBarrier
\section{Conclusion}
PoSE combines predictive and multiscale structural evidence
to detect anomalies that forecast errors alone can miss.
Our analysis characterizes the energy that survives forecast
adaptation and the role of origin disagreement in aggregation.
Experiments show consistent univariate gains over plain forecast
error under the default setting. The additional inference setting
yields higher scores on TSB-AD-U and EasyTSAD.
Multivariate performance remains dataset-dependent, and
reliance on representative reference histories limits deployment.

\FloatBarrier


\begin{thebibliography}{99}
\bibitem{chronos2} A.~F. Ansari \emph{et al.}, ``Chronos-2: From univariate to universal forecasting,'' arXiv:2510.15821, 2025.
\bibitem{timesfm} Google Research, ``TimesFM repository and TimesFM-2.5 release,'' [Online]. Available: \url{https://github.com/google-research/timesfm}
\bibitem{toto} Datadog, ``Toto-2.0 model card,'' [Online]. Available: \url{https://huggingface.co/Datadog/Toto-2.0-313m}
\bibitem{tsbad} Q.~Liu and J.~Paparrizos, ``The elephant in the room: Towards a reliable time-series anomaly detection benchmark,'' in \emph{Proc. NeurIPS Datasets and Benchmarks}, 2024.
\bibitem{oneliners} X.~Zhu, L.~Carpentier, and M.~Verbeke, ``When foundation models are one-liners: Limitations and future directions for time series anomaly detection,'' in \emph{Proc. ICLR}, 2026.
\bibitem{malhotra2015} P.~Malhotra, L.~Vig, G.~Shroff, and P.~Agarwal, ``Long short term memory networks for anomaly detection in time series,'' in \emph{Proc. ESANN}, 2015.
\bibitem{hundman2018} K.~Hundman, V.~Constantinou, C.~Laporte, I.~Colwell, and T.~S\"oderstr\"om, ``Detecting spacecraft anomalies using LSTMs and nonparametric dynamic thresholding,'' in \emph{Proc. ACM SIGKDD}, 2018.
\bibitem{jackson1979} J.~E. Jackson and G.~S. Mudholkar, ``Control procedures for residuals associated with principal component analysis,'' \emph{Technometrics}, vol.~21, no.~3, pp.~341--349, 1979.
\bibitem{tipping1999} M.~E. Tipping and C.~M. Bishop, ``Probabilistic principal component analysis,'' \emph{J. Roy. Statist. Soc. B}, vol.~61, no.~3, pp.~611--622, 1999.
\bibitem{qin} S.~J. Qin, ``Survey on data-driven industrial process monitoring and diagnosis,'' \emph{Annu. Rev. Control}, vol.~36, no.~2, pp.~220--234, 2012.
\bibitem{page1954} E.~S. Page, ``Continuous inspection schemes,'' \emph{Biometrika}, vol.~41, no.~1/2, pp.~100--115, 1954.
\bibitem{catch22} C.~H. Lubba, S.~S. Sethi, P.~Knaute, S.~R. Schultz, B.~D. Fulcher, and N.~S. Jones, ``catch22: CAnonical Time-series CHaracteristics,'' \emph{Data Min. Knowl. Discov.}, vol.~33, no.~6, pp.~1821--1852, 2019.
\bibitem{ncl} X.~Zhou, Y.~Wang, H.~Xu, W.~Liang, and G.~Pang, ``Normality constraint learning: Adapting foundation models for time series anomaly detection,'' arXiv:2610.06453, 2026.
\bibitem{star} H.~Cheng \emph{et al.}, ``STAR: Boosting time series foundation models for anomaly detection through state-aware adapter,'' arXiv:2510.16014, 2025.
\bibitem{chronosad} U.~Khan \emph{et al.}, ``ChronosAD: Leveraging time series foundation models for accurate anomaly detection,'' arXiv:2606.01300, 2026.
\bibitem{melding} R.~J.~B. Goudie, A.~M. Presanis, D.~Lunn, D.~De~Angelis, and L.~Wernisch, ``Joining and splitting models with Markov melding,'' \emph{Bayesian Anal.}, vol.~14, no.~1, pp.~81--109, 2019.
\bibitem{composite} C.~Varin, N.~Reid, and D.~Firth, ``An overview of composite likelihood methods,'' \emph{Statist. Sinica}, vol.~21, pp.~5--42, 2011.
\bibitem{easy} H.~Si \emph{et al.}, ``TimeSeriesBench: An industrial-grade benchmark for time series anomaly detection models,'' arXiv:2402.10802, 2024.
\bibitem{tab} X.~Qiu \emph{et al.}, ``TAB: Unified benchmarking of time series anomaly detection methods,'' \emph{Proc. VLDB Endow.}, vol.~18, no.~9, pp.~2775--2789, 2025.
\bibitem{mtsbench} X.~Zhou, C.~Brif, and I.~Lourentzou, ``mTSBench: Benchmarking multivariate time series anomaly detection and model selection at scale,'' \emph{Trans. Mach. Learn. Res.}, 2026.
\bibitem{vus} J.~Paparrizos, P.~Boniol, T.~Palpanas, R.~S. Tsay, A.~Elmore, and M.~J. Franklin, ``Volume under the surface: A new accuracy evaluation measure for time-series anomaly detection,'' \emph{Proc. VLDB Endow.}, vol.~15, no.~11, pp.~2774--2787, 2022.
\bibitem{tranad} S.~Tuli, G.~Casale, and N.~R. Jennings, ``TranAD: Deep transformer networks for anomaly detection in multivariate time series data,'' \emph{Proc. VLDB Endow.}, vol.~15, no.~6, pp.~1201--1214, 2022.
\bibitem{omni} Y.~Su \emph{et al.}, ``Robust anomaly detection for multivariate time series through stochastic recurrent neural network,'' in \emph{Proc. ACM SIGKDD}, 2019.
\bibitem{timesnet} H.~Wu \emph{et al.}, ``TimesNet: Temporal 2D-variation modeling for general time series analysis,'' in \emph{Proc. ICLR}, 2023.
\bibitem{usad} J.~Audibert \emph{et al.}, ``USAD: Unsupervised anomaly detection on multivariate time series,'' in \emph{Proc. ACM SIGKDD}, 2020.
\bibitem{moment} M.~Goswami, K.~Szafer, A.~Choudhry, Y.~Cai, S.~Li, and A.~Dubrawski, ``MOMENT: A family of open time-series foundation models,'' in \emph{Proc. ICML}, 2024.
\bibitem{tspulse} V.~Ekambaram \emph{et al.}, ``TSPulse: Tiny pre-trained models with disentangled representations for rapid time-series analysis,'' in \emph{Proc. ICLR}, 2026.
\bibitem{timercd} T.~Lan \emph{et al.}, ``Towards foundation models for zero-shot time series anomaly detection: Leveraging synthetic data and relative context discrepancy,'' in \emph{Proc. ICML}, 2026, pp.~62494--62529.
\end{thebibliography}
\end{document}